%% file: main.tex
\PassOptionsToPackage{table}{xcolor}
\documentclass[10pt,twocolumn,letterpaper]{article}

\usepackage[pagenumbers]{cvpr} 

\input{preamble}
\definecolor{cvprblue}{rgb}{0.21,0.49,0.74}
\usepackage[pagebackref,breaklinks,colorlinks,allcolors=cvprblue]{hyperref}
\usepackage[pagebackref,breaklinks,colorlinks,allcolors=cvprblue]{hyperref}

\definecolor{secbg}{HTML}{E9F0F8}
\definecolor{numbg}{HTML}{FDE6D6}
\definecolor{mcbg}{HTML}{FFF4C7}
\definecolor{stbg}{HTML}{DFF0F7}
\definecolor{dybg}{HTML}{EDE4F7}
\definecolor{oursbg}{HTML}{EDEDED}
\definecolor{rk1}{HTML}{4FC25A}
\definecolor{rk2}{HTML}{A6E3A1}
\definecolor{rk3}{HTML}{D8F3D4}
\newcommand{\rkA}{\cellcolor{rk1}1}
\newcommand{\rkB}{\cellcolor{rk2}2}
\newcommand{\rkC}{\cellcolor{rk3}3}
\newcommand{\rot}[1]{\multicolumn{1}{c}{\makebox[0pt][l]{\rotatebox{60}{\textit{#1}}}}}
\newcommand{\thickhline}{\noalign{\hrule height 0.9pt}}

\usepackage{capt-of}

\usepackage[most]{tcolorbox}   
\usepackage{listings}
\usepackage{textcomp}           
\definecolor{codegray}{gray}{0.95}
\def\confName{CVPR}
\def\confYear{2027}

\title{RayCode: Thinking with Rays for Zero-Shot Spatial Reasoning}

\author{
\textbf{Zhengyi Lu} \quad
\textbf{Aswini Sivakumar} \quad
\textbf{Yao Qiang} \\
Department of Computer Science and Engineering, Oakland University \\
Rochester, MI 48309 \\
{\tt\small \{zhengyilu, aswinisivakumar, qiang\}@oakland.edu}
}

\begin{document}
\twocolumn[{%
\renewcommand\twocolumn[1][]{#1}%
\maketitle
\begin{center}
    \centering
    \includegraphics[width=1\textwidth]{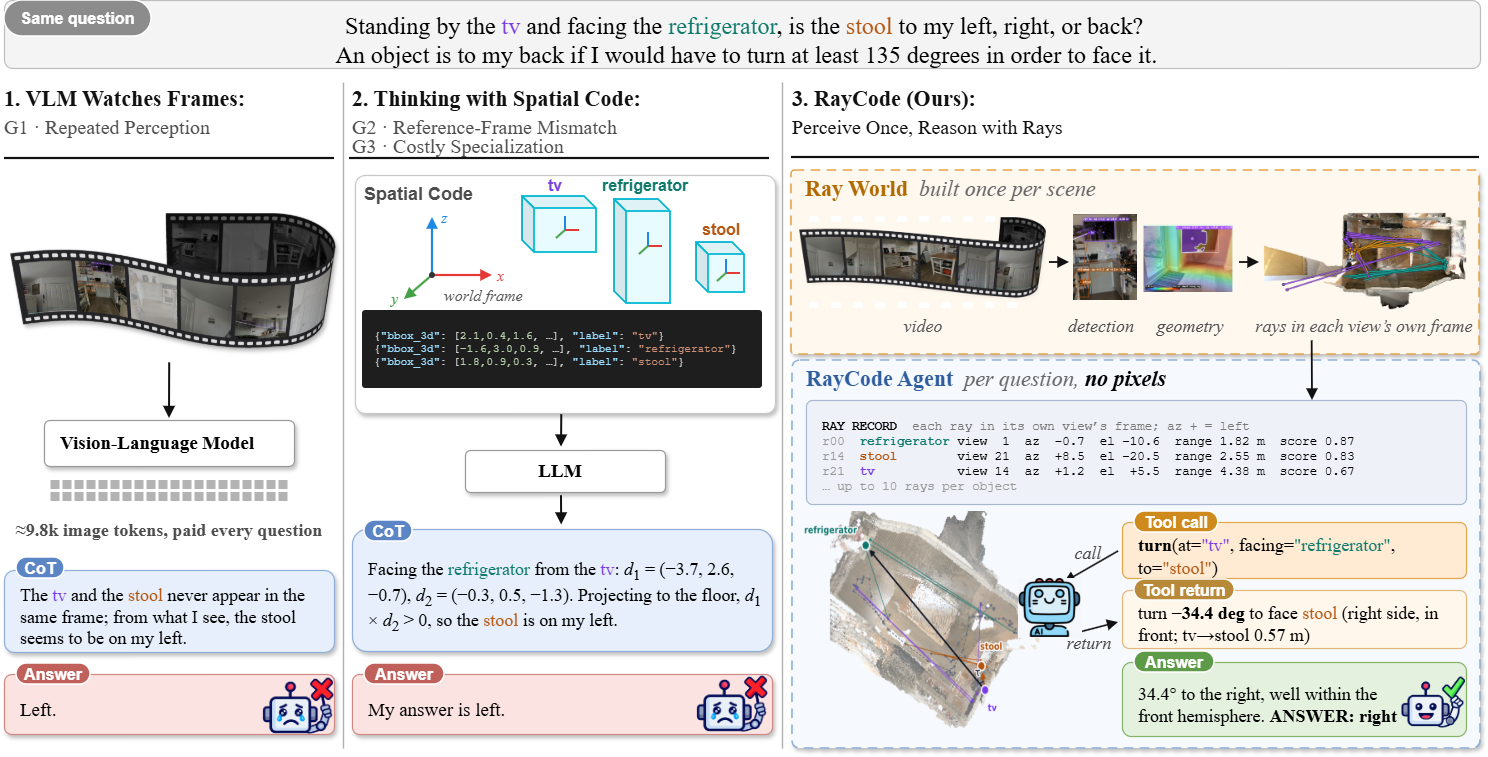}
    
\captionof{figure}{\textbf{Three ways to answer the same direction question.} (1) A VLM reprocesses sampled frames for each question without seeing all three objects together (G1). (2) Spatial code relies on the LLM to transform coordinates into the question's reference frame, leading to a left--right reversal (G2); correcting such errors has required training (G3). (3) Our RayCode constructs a Ray World once per scene. A zero-shot agent then reads the ray record, calls \texttt{turn}, and answers correctly.}
\label{fig:teaser}
\end{center}
}]
\input{sec/0_abstract}    
\input{sec/1_intro}
\input{sec/2_relatedwork}
\input{sec/3_method}
\input{sec/4_experiments}

\input{sec/5_results}

\input{sec/6_conclusion}

{
    \small
    \bibliographystyle{ieeenat_fullname}
    \bibliography{main}
}

\input{sec/7_suppl}

\end{document}

%% file: sec/0_abstract.tex
\begin{abstract}
Multimodal large language models still struggle with spatial reasoning from video, most of all with direction. Existing video-based models typically reprocess frames for each query. Models that read world-frame scene descriptions must transform coordinates into the query’s reference frame themselves, often confusing left and right. We propose RayCode, a training-free agent that leverages the representation passed from perception to reasoning. Perception builds a Ray World once per scene, encoding each detected object as a ray in the coordinate frame of its own viewpoint. For each query, a general-purpose LLM reads a compact ray record and calls calibrated ray tools to compute directions, distances, sizes, and spatial ordering in the query’s reference frame, without accessing images or world coordinates. Compared with the same model processing video frames directly, RayCode gains 5.5 points on VSI-Bench and 10.0 points on STI-Bench while using fewer than half as many input tokens, and especially 29.1 points on relative-direction related tasks. 
\end{abstract}

%% file: sec/1_intro.tex
\vspace{- 5mm}
\section{Introduction}
\label{sec:intro}

After briefly looking around a kitchen, for example, a person can recall which side of the sink the fridge is on, estimate how far the table is from the door, and remember whether the oven or the microwave appeared first. 
This ability to organize visual observations and reason about size, distance, direction, and order is central to visual-spatial intelligence~\cite{gardner,vsibench}, which plays a key role in robotics, autonomous driving, and augmented reality. Beyond recalling observed relationships, spatial reasoning also requires interpreting the layout from viewpoints that were never directly observed. This requires a coherent spatial representation that extends beyond any single observed view. Humans can construct such a representation by integrating a few views of an environment into a persistent spatial layout~\cite{shelton2001,mou2002}.


In computer vision and robotics, spatial understanding has traditionally relied on explicit 3D representations, including reconstructed scene geometry~\cite{dust3r,vggt}, 3D scene graphs~\cite{conceptgraphs,hydra}, and point clouds for 3D question answering~\cite{scanqa,sqa3d,threedllm}. While these approaches explicitly encode scene geometry, multimodal large language models (MLLMs) have more recently emerged as an alternative, learning to interpret scenes directly from visual and textual inputs~\cite{llava,gpt4o,gemini25,qwen3vl,llavavideo}. However, recognizing objects does not imply understanding how they are arranged in 3D. These models can often identify what    is present but struggle to determine where objects are relative to one another, even when trained on spatial data or augmented with depth and reconstruction features~\cite{vlm3r,spatialmllm}. VSI-Bench~\cite{vsibench} further demonstrated that MLLMs still struggle to integrate observations across views into a consistent global layout.

Recent work addresses this challenge along two directions, as shown in \cref{fig:teaser}, which together expose three persistent gaps. The first one aims to strengthen the ability of vision-language model (VLM) to perceive and reason directly through additional spatial data~\cite{sensenovasi,spatialladder}, geometry or pose features~\cite{vlm3r,cambrianp}, or long-video memory~\cite{vlm2,qgeomem}. However, \textbf{G1, repeated perception} remains unresolved, as the model needs to reprocess video frames for each query. Processing just 32 frames can require nearly 10,000 input tokens, while the limited frame budget leaves potentially useful views unseen~\cite{revsi,cambrians}. 
The second approach tries to separate perception from reasoning by enabling an LLM to reason over labeled 3D boxes~\cite{tsc}, generate programs that call 3D tools~\cite{pyspatial,vadar}, or query reconstructed scene memory~\cite{reasmory,graft}. However, these methods still face \textbf{G2, reference-frame mismatch}, as the scene representation may use a different reference frame from the one required by the query. When shifting between these frames, the LLM may reverse left and right despite otherwise correct reasoning~\cite{tsc}, or default to the camera’s viewpoint rather than adopt the requested one~\cite{gca}. Finally, both directions suffer from \textbf{G3, costly specialization}. They rely either on training with curated data, whose benefits may not generalize beyond the target benchmark~\cite{visra}, or on specialized tool agents that rerun reconstruction, rendering, detection, or tracking for each question~\cite{think3d,gca,visra,r3d}.

These gaps share one origin: perception hands reasoning either nothing, so every query starts again from the pixels, or a world frame that the LLM must convert by itself. We therefore rethink what perception should hand over and propose \textbf{RayCode}, a training-free spatial-reasoning agent. Its geometric core, the \emph{Ray World}, is built once per scene from camera rays and reused across all queries about that scene, avoiding repeated perception (G1). Specifically, these rays connect image pixels to 3D geometry~\cite{nerf,lfn,raydiffusion} and feed-forward reconstruction methods now estimate a ray and metric depth for each pixel~\cite{mapanything,da3}. We aggregate these estimates within each detection into a single object ray extending from the camera to the detected object. For each query, the agent reads a concise record listing the rays associated with the objects named in the query, as illustrated in \cref{fig:teaser}. However, reasoning directly from these values is unreliable because LLMs can make sign errors during multi-step coordinate transformations and arithmetic~\cite{tsc,gca}. This motivates delegating geometric computation to tools, following prior work that equips language models with calculators and interpreters~\cite{pal,toolformer}. Our RayCode therefore delegates spatial and temporal calculations to ray tools, which compute signed turn angles, distances, object sizes, first-appearance times, and camera motion from the Ray World in milliseconds. Furthermore, each ray in the record remains in its own viewpoint’s frame, while the tools compute spatial relations in the frame specified by the query without exposing world coordinates to the LLM, addressing the reference-frame mismatch problem (G2). Finally, since each tool is calibrated on a separate split and returns a measurement with a reliability estimate, without comparing answer options, the general LLM can then interpret these measurements and answer queries without additional training, thus avoiding any costly specialization (G3).

We evaluate RayCode on VSI-Bench~\cite{vsibench}, STI-Bench~\cite{stibench}, and R3D-Bench~\cite{r3d} using the same frozen LLM throughout. These benchmarks cover walk-through videos, moving cameras in tabletop, indoor, and driving scenes, and egocentric sequences with depth, respectively. Compared with the same model processing video frames, RayCode improves scores by 5.5 points on VSI-Bench and 10.0 points on STI-Bench while using fewer than half as many input tokens. The largest gain is in relative-direction reasoning, where accuracy improves by 29.1 points with fewer left--right reversals. Additionally, RayCode's performance on comparative questions is similar to that obtained with ground-truth 3D boxes on R3D-Bench.


Our main contributions are summarized as follows:
\begin{itemize}
  \item We show that a world-frame scene description makes the LLM change reference frames by itself, reversing left and right about three times as often as with the same perception given as rays. We propose the Ray World, a representation that keeps every observation as a ray in its own viewpoint's frame and exposes no world coordinates.
  \item We propose RayCode, a training-free agent: perception builds the Ray World once per scene, and a general LLM reads the measured rays and calls calibrated ray tools without seeing a pixel.
  \item On VSI-Bench and STI-Bench, RayCode outperforms the same model watching the video while reading fewer than half the tokens, with the largest gain on relative direction.
\end{itemize}

%% file: sec/2_relatedwork.tex
\section{Related Work}
\label{sec:related}

\paragraph{VLM-centered spatial reasoning.}
One route strengthens the VLM itself, driven by videos, dynamic scenes and egocentric benchmarks~\cite{vsibench,stibench,r3d}. It covers training on synthetic spatial QA~\cite{spatialvlm,spatialrgpt}, larger spatial datasets and curricula~\cite{sensenovasi,spatialladder,chainspace}, spatial tokens from reconstruction, spatial encoders or camera poses~\cite{vlm3r,spacetokens,spatialmllm,cambrianp}, native 3D grounding or relations distilled from geometry models~\cite{n3dvlm,mvrd}, and memory for long videos~\cite{vlm2,longspace,qgeomem}.
Another route keeps the model frozen and gives it tools, from programs that call vision modules~\cite{visprog,vipergpt} and their 3D extensions~\cite{vadar,pyspatial,tvp} to agents that call reconstruction, detection and tracking over several rounds~\cite{think3d,gca,visra,r3d}.
In both routes, the reasoner is a VLM watching frames. Our tools instead compute on a Ray World built once per scene, and the LLM never sees a pixel.

\paragraph{Reasoning over spatial code.}
Our work follows the route in which perception writes the scene as an explicit structure that an LLM reads. Examples include 3D scene graphs for planning and grounding~\cite{sayplan,conceptgraphs,llmgrounder}, structured commands or oriented boxes~\cite{scenescript,spatiallm}, cognitive maps and structured steps for video~\cite{vsibench,spatialmind}, semantic memories, 3D cognitive maps and scene-graph tools~\cite{reasmory,cog3dmap,graft}, and question-specific frames or symbolic layouts for images~\cite{allocentricperceiver,sympl,saturn}.
Closest to our work is Thinking with Spatial Code~\cite{tsc}, which parses a video into labeled 3D boxes for an LLM and uses reinforcement learning to correct viewpoint and direction errors. Among training-free methods, TRACE~\cite{trace} prompts the model to write a room-aligned scene representation before reasoning, and GraFT~\cite{graft} gives a frozen VLM symbolic tools over a 3D scene graph.
These methods hand over boxes and values in a world frame. RayCode hands over measured rays, each in its own viewpoint's frame, with calibrated tools that answer in the frame of the question.

%% file: sec/3_method.tex

\section{Method}
\label{sec:method}

\begin{figure*}
    \centering
    \includegraphics[width=1\linewidth]{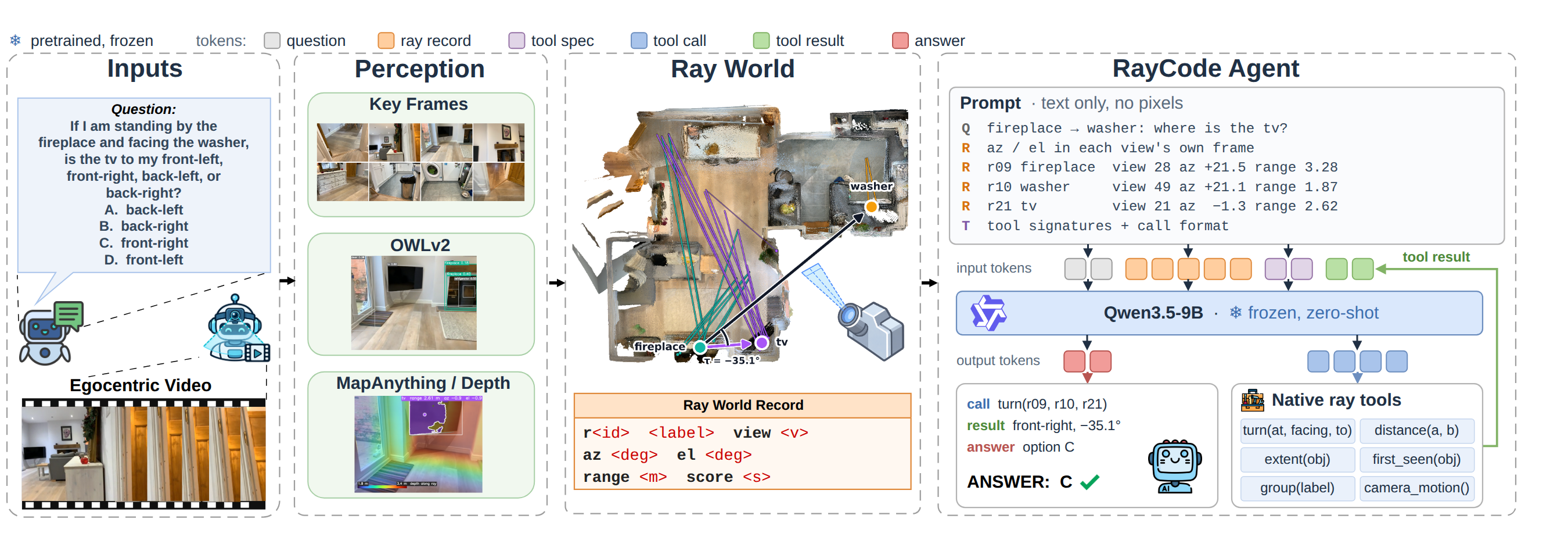}
    \vspace{-8mm}
    \caption{\textbf{Overview of RayCode.} Perception compiles the video into a Ray World once per scene, keeping each detection as a ray in its own view's coordinate frame. For each question, a frozen LLM receives only text, including the question, a compact ray record, and tool specifications. At each step, the LLM either calls a tool and receives its output as additional context or returns the final answer, without ever accessing images.}
    \vspace{-5mm}
    \label{fig:overview}
\end{figure*}

\paragraph{Problem Formulation and Overview.}
\label{sec:formulation}


Our approach addresses visual question answering using a frozen LLM that reasons without direct access to pixels. Given a scene observation $\mathcal{O}$, which may be a video $\{I_t\}_{t=1}^{T}$, an image, or an egocentric sequence with depth, and a query $q$, our goal is to generate an answer $\hat{a}$ without additional model training.

RayCode consists of two main components, a perception module and an LLM agent, as illustrated in \cref{fig:overview}. The perception module $P$ converts the scene observation $\mathcal{O}$ into a Ray World as $\mathcal{W}=P(\mathcal{O})$. $\mathcal{W}$ here is a geometric representation constructed from camera rays. Since $\mathcal{W}$ is independent of the query, it is built once per scene and reused across all queries about that scene. For each query $q$, the LLM receives a ray record $\rho=\mathcal{R}(\mathcal{W},q)$, listing the rays associated with the objects named in $q$, along with access to ray tools $\mathcal{T}=\{f_j\}$. Each tool computes a calibrated measurement $f_j(\mathcal{W},\cdot)$ from the Ray World.
The LLM then answers $q$ over several rounds of tool calls. Let $h_n$ denote the history at round $n$, i.e., everything the LLM has read so far, with $h_0=(\mathcal{S},\rho,q)$ and $\mathcal{S}$ the system prompt. In each round, the LLM policy $\pi$ outputs $u_n$, either tool calls or the final answer $\hat{a}$, and the calls are executed on $\mathcal{W}$:
\begin{equation}
  \begin{aligned}
    &u_n \sim \pi(\cdot\mid h_n), \\
    &o_n=\mathcal{T}(u_n;\mathcal{W}),\\
    &h_{n+1} = h_n\oplus(u_n,o_n),
  \end{aligned}
  \label{eq:agent}
\end{equation}
where $o_n$ contains the returned measurements and $\oplus$ appends to the history. The process ends when $u_n$ is $\hat{a}$. 


RayCode differs from existing tool agents in the inputs to its reasoning policy and tools. In Think3D, GCA, and ViSRA, the policy processes video frames and tools operate on raw observations, $o_n=\mathcal{T}(u_n;\mathcal{O})$, potentially rerunning reconstruction, rendering, detection, or tracking~\cite{think3d,gca,visra,r3d}. In RayCode, neither $\pi$ nor $\mathcal{T}$ accesses $\mathcal{O}$ directly. All visual processing occurs once during scene construction, after which tools operate on $\mathcal{W}$ in milliseconds. The ray record and tool outputs provide measurements with reliability estimates, leaving their interpretation and the final answer to the LLM.

\vspace{-0.5 cm}
\paragraph{Perception.}
\label{sec:perception}

The perception module $P$ is built from separate models, each replaceable without changing downstream processing, more details in Appendix Sec. A. $P$ outputs a camera pose and timestamp for each keyframe, along with a label, score, and set of 3D points for each detection.

Specifically, we divide each video into equal-duration intervals and keep the sharpest frame of each as a keyframe~\cite{zhou2014colormap}. An open-vocabulary detector runs on the keyframes, with the object nouns of the benchmark's questions as its fixed vocabulary. We detect on 64 keyframes, which are also reconstructed, and on a denser set of 128 that only records when each object first appears. When a question describes an object in a given frame instead of naming its category, a VLM draws its box in that frame directly. 

For reconstruction, a feed-forward model processes each video in a single pass to estimate per-pixel rays and depth, camera poses, and metric scale. Each detection keeps the confidently reconstructed points inside its box that lie near the dominant depth, which removes the background without segmentation masks. For single images, we instead use a monocular metric depth model. For egocentric sequences, we use the recorded depth.

\paragraph{Ray World.}
\label{sec:rayworld}

World-coordinate representations usually require the LLM to transform reference frames and track handedness, leading to the reference-frame mismatch problem (G2). Ray World addresses this by keeping world coordinates internal and exposing only observations expressed in their own viewpoint frames and measurements returned by geometric tools. These measurements include distances between objects and signed turns from a viewpoint. Internally, the tools use relative object displacements and an estimated up direction, which defines the horizontal plane and the orientation used to distinguish left from right.


\noindent\emph{Camera and object rays.} A camera at viewpoint $v$, with center $\mathbf{c}_v$, camera-to-world rotation $\mathbf{R}_v$, and intrinsics $\mathbf{K}$, maps a pixel $\mathbf{x}$ to the ray via:
\begin{equation}
\ell_v(\mathbf{x})=
{\mathbf{c}_v+\lambda\,\mathbf{R}_v\mathbf{u}:\lambda\geq 0},
\qquad
\mathbf{u}=
\frac{\mathbf{K}^{-1}\tilde{\mathbf{x}}}
{\lVert\mathbf{K}^{-1}\tilde{\mathbf{x}}\rVert},
\label{eq}
\end{equation}
where $\tilde{\mathbf{x}}$ is the homogeneous pixel coordinate and $\mathbf{u}$ is the unit ray direction in the camera frame. The visible surface point lies somewhere along this ray. Its direction follows from the pixel location and camera intrinsics, while its range $\lambda$ is obtained from estimated depth. Here, range denotes Euclidean distance from the camera, rather than depth along the optical axis.

Specifically, an object ray $r=(v,k,s,\mathbf{u},d)$ summarizes one detection from viewpoint $v$, with object label $k$, detection score $s$, unit direction $\mathbf{u}$, and range $d$. Let $\mathbf{z}$ be the median of the detection's retained 3D points, expressed in camera coordinates. The representative range and direction are  $d=\lVert\mathbf{z}\rVert$ and $\mathbf{u}=\mathbf{z}/d$, respectively. Thus, each object ray retains both the estimated object location relative to the camera and the viewpoint from which it was observed.

\begin{figure}[t]
  \centering
  \includegraphics[width=\linewidth]{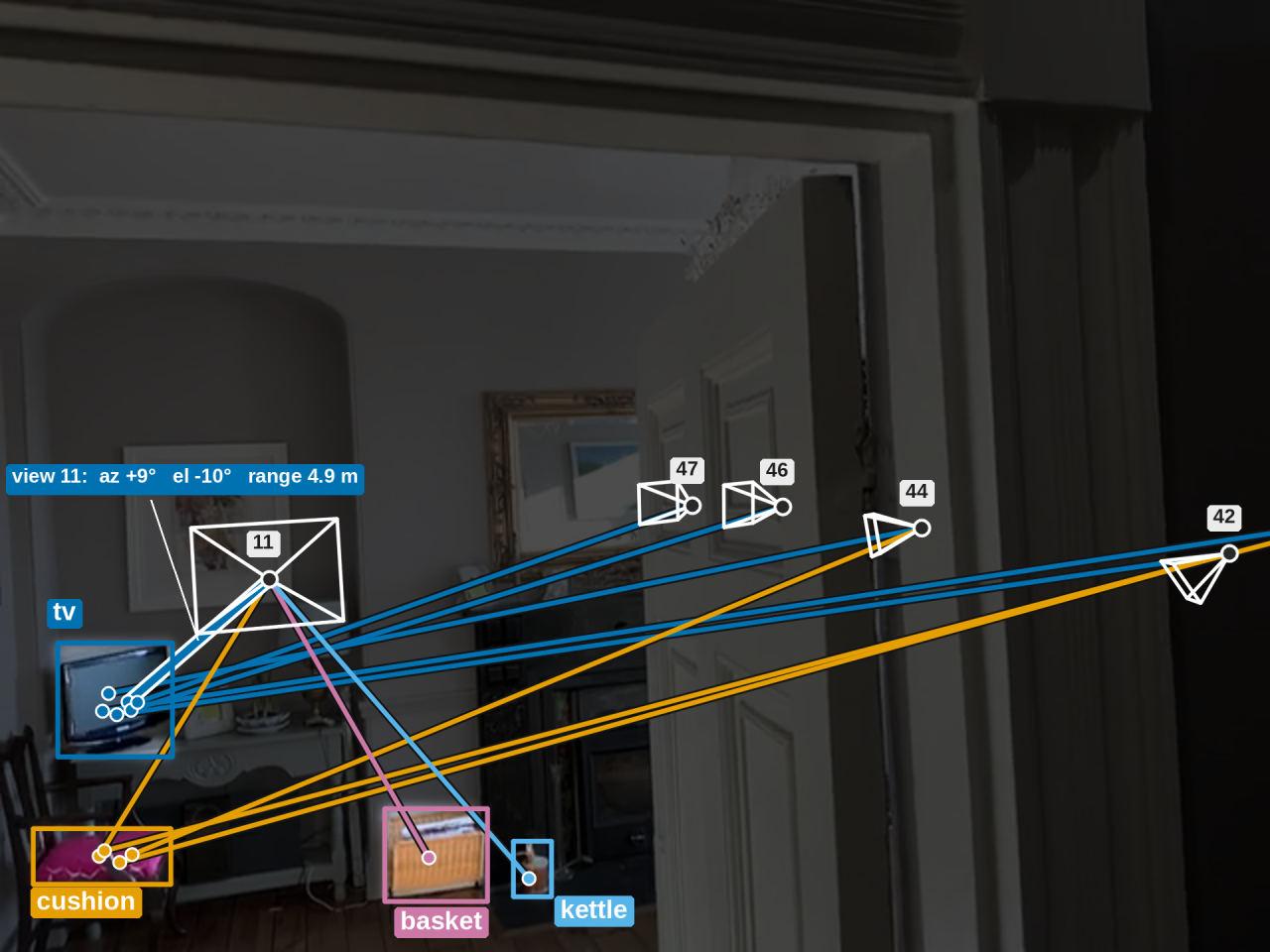}
  \vspace{-3mm}
  \caption{\textbf{Rays from many viewpoints in one keyframe.} Frustums depict camera poses from a VSI-Bench video, colored segments represent object rays, and boxes mark detections in the displayed frame. The LLM receives only the numerical representation from the ray world.}
  \vspace{-0.4 cm}
  \label{fig:rays}
\end{figure}

In the ray record, the direction is expressed as azimuth and elevation in a coordinate frame aligned with the estimated up direction. Let $\mathbf{g}$ be the unit vector obtained by normalizing the mean camera up direction. Let $\mathbf{f}_v$ be the camera's forward direction projected onto the plane orthogonal to $\mathbf{g}$ and normalized. The left direction is denoted as $\mathbf{l}_v=\mathbf{g}\times\mathbf{f}_v$. The azimuth and elevation are then formulated as:  $\alpha=\operatorname{atan2}(\mathbf{R}_v\mathbf{u}\cdot\mathbf{l}_v,\,\mathbf{R}_v\mathbf{u}\cdot\mathbf{f}_v)$ and $\beta=\arcsin(\mathbf{R}_v\mathbf{u}\cdot\mathbf{g})$, respectively. A ray can therefore be read as an observation such as ``from viewpoint 11, the TV is $9^\circ$ to the left, $10^\circ$ below, and $4.9$ m away'', as shown in the highlighted ray of \cref{fig:rays}. These values describe the object relative to its observation viewpoint without exposing world coordinates. Their directional accuracy depends on the estimated geometry and up direction.


\noindent\emph{Combining observations across viewpoints.}
Rays from different viewpoints become comparable through their camera poses. Each pose places the end point of a ray at $\mathbf{x}(r)=\mathbf{c}_v+d\,\mathbf{R}_v\mathbf{u}$ in an internal frame that is never exposed. As shown in \cref{fig:rays}, rays from cameras up to 3\,m apart end within a median of 9\,cm of the keyframe's own ray to the same object, about $1^\circ$ in direction.

The ray tools further use this agreement in three formats. First, \emph{association} groups rays of the same label into an instance when their end points lie within a size-dependent gate, more detail in Appendix Sec. B.2. Each instance records its number of viewpoints, its extent, and its first-seen time. Second, the \emph{position} $\mathbf{p}$ of an instance is the geometric median of its rays' end points, which does not depend on the orientation of the internal frame. Third, \emph{relations} are computed only from differences between positions $\mathbf{p}$ and the unit vector $\mathbf{g}$. Let $\mathbf{d}_{ab}=\Pi_{\mathbf{g}}(\mathbf{p}_b-\mathbf{p}_a)$ be the horizontal displacement from instance $a$ to $b$, where $\Pi_{\mathbf{g}}$ projects onto the plane orthogonal to $\mathbf{g}$. The central relation is the signed turn $\tau(a;b,c)=\operatorname{atan2}\big((\mathbf{d}_{ab}\times\mathbf{d}_{ac})\cdot\mathbf{g},\allowbreak\,\mathbf{d}_{ab}\cdot\mathbf{d}_{ac}\big)$, the angle by which an observer at $a$ facing $b$ must turn to face $c$, positive to the left. It equals the azimuth $\alpha$ with the camera replaced by an imagined observer, so the tool performs the frame change instead of the LLM.

Furthermore, the Ray World of a scene, which is denoted as $\mathcal{W}=(\{r_i\},\{(\mathbf{R}_v,\mathbf{c}_v)\},\mathbf{g})$, consists of its object rays, their viewpoints, and the up direction. The LLM receives the rays only as numbers in the ray record. Different questions read different parts of $\mathcal{W}$. Directions and route turns use the ray directions, while distances, heights, and sizes use the ranges and are therefore reported with a calibrated reliability. Counts and appearance order use the instances, and camera motion and floor area use the poses. Specifically, answering a question about a single frame requires only that viewpoint’s rays, with no camera pose needed.

Finally, all outputs depend only on relative positions and $\mathbf{g}$. Under a global transformation $\mathbf{x}\mapsto\gamma\mathbf{Q}\mathbf{x}+\mathbf{t}$, where $\mathbf{Q}$ is orthogonal and $\gamma>0$, rotations and translations leave answers unchanged, uniform scaling multiplies metric values by $\gamma$, and reflections ($\det\mathbf{Q}=-1$) reverse the sign of every azimuth and turn. Handedness is therefore determined entirely by the reconstruction. Mirroring is a perception error that the tools can neither introduce nor detect. Our ablation studies in \Cref{sec:exp_ablation} further verify invariance under rigid motions and sign reversal under reflection.


\paragraph{Ray Record.}
\label{sec:record}
For each question, we match object names in the question and answer options to the detector vocabulary and select up to ten highest-confidence rays per matched label. Each ray occupies one line containing its viewpoint index, azimuth, elevation, range, detection score, and an identifier such as \texttt{r21}, which lets a tool call refer to this particular ray. Other labels appear only with their ray counts, while camera poses remain internal Fig. A1.

The record contains no world coordinates, fused object representations, or precomputed spatial relations. Each ray describes an observation in its own viewpoint's frame, together with its detection confidence, leaving all cross-view computation to the tools. For questions naming three objects, the record typically uses about 4,000 tokens, largely independent of video length.



\paragraph{Ray Tools.}
\label{sec:tools}
Ray tools operate on object names, instance identifiers, or ray identifiers. Each tool exposes a name, an argument schema, and a brief description to the LLM, while its implementation remains internal. For walk-through videos, the available tools are \texttt{turn}, \texttt{heading\_change}, \texttt{distance}, \texttt{extent}, \texttt{first\_seen}, \texttt{group}, \texttt{floor\_area}, \texttt{rays}, and \texttt{calc}. Moving-camera videos additionally support \texttt{camera\_motion}, \texttt{camera\_speed}, \texttt{camera\_pose}, \texttt{box}, and \texttt{offset}, as illustrated in Appendix Fig. A1.

Perceptual measurements can contain systematic bias and noise, so the tools provide calibrated estimates together with reliability information. Calibration parameters are fitted on a separate split fixed before evaluation. For each positive-valued measurement channel, the multiplicative bias $b$ is defined by the median log ratio of the raw measurement to the ground truth, as $\log b=\operatorname{median}_i\log\frac{m_i}{y_i}$,
where $m_i$ and $y_i$ denote the raw measurement and ground truth, respectively. The log-space spread $\sigma$ is estimated using a robust standard deviation of these log ratios. Given a raw measurement $m$, the tool returns the corrected estimate $m'=m/b$, the interval $[m'e^{-\sigma},m'e^{\sigma}]$, and the original measurement $m$. This interval has a nominal 68\% interpretation under an approximately Gaussian log-error model.

For measurements with limited geometric reliability, category priors provide additional information. In particular, the longest-dimension estimate combines $m'$ with the typical category size $\mu$, whose log-space spread is $\sigma_\mu$. Inverse-variance weighting in log space gives $\log\hat{y}=w\log m'+(1-w)\log\mu$ with $w=\sigma_\mu^{2}/(\sigma^{2}+\sigma_\mu^{2})$. The tool reports both inputs and their weights. When a spatial relation admits different measurements, the tool returns the alternatives and indicates which better matched the ground truth on the calibration split. Examples include center distance for ``how far apart'' and surface gap for ``which is nearest.''

Tools return measurements and their conventions, leaving interpretation and answer selection to the LLM. For example, \texttt{turn} returns a signed angle such as $+51^\circ$ with its sign convention, without selecting an option. The LLM applies the query's spatial definitions, such as reading $|\tau|>135^\circ$ as ``behind'' when so specified.

The reasoning interface remains unchanged across input types, while perception components and available tools vary with the observations. When a new question type requires an additional measurement, a corresponding calibrated tool can be added through the same interface.

\paragraph{RayCode Agent.}
\label{sec:agent}
Precomputing all quantities required by each question type~\cite{tsc} requires predefined rules for selecting and formatting those quantities. RayCode instead lets the LLM choose which measurements to request, which objects to examine, and how to combine the results, while geometric computation remains within the calibrated tools. It does this in three stages.

First, the agent reads the system prompt $\mathcal{S}$, the ray record, and the question. The prompt defines the agent's role, explains the record, and provides a general procedure: identify the quantities needed, select appropriate tools, batch the required measurements whenever possible, and answer once sufficient evidence is available. It also instructs the agent to use calibrated outputs without manual adjustment and to avoid deriving directions or distances directly from ray values. The prompt does not prescribe tools for specific question types, so tool selection is guided by the tool descriptions. The same prompt is used across all benchmarks and is reproduced in the appendix.

Second, the agent requests measurements through the model's native function-calling interface, which implements \cref{eq:agent}. Tools are specified by JSON schemas, and their results are returned as tool messages. Each round can include multiple calls, such as one \texttt{distance} call per candidate object, followed by further calls if additional measurements are needed.

Third, the agent answers under two rules. Each answer must be supported by at least one measurement returned by a tool, so if the initial action $u_0$ is already a final answer, the agent is prompted once to obtain a measurement first. The interaction also proceeds for at most $N=6$ rounds. If this budget is exhausted without a final answer, the model receives one additional prompt to answer from the available results with thinking disabled.





%% file: sec/4_experiments.tex
\section{Experiments}
\label{sec:experiments}
\vspace{-0.2 cm}
\paragraph{Benchmarks.}
VSI-Bench~\cite{vsibench} covers eight tasks on indoor videos, from object counting to route planning. STI-Bench~\cite{stibench} covers tabletop, indoor, and driving videos, with five tasks on camera motion and three on metric geometry in single frames. A concurrent audit~\cite{resti} finds that the rank of the correct option among sorted choices leaks the answer. For comparability, we use the original release and do not tell the agent about this bias. R3D-Bench~\cite{r3d} tests quantitative reasoning on egocentric wearable sequences with depth and camera poses. We evaluate its seven categories that involve no volume or pouring simulation.

\paragraph{Agent.} RayCode uses Qwen3.5-9B, served through vLLM with native function calling and thinking enabled. The temperature is set to 0, with limits of 3{,}000 output tokens per turn, six interaction rounds, and eight tool calls per round. A single system prompt is shared across all benchmarks, while the tool set is adapted to each input type.


\paragraph{Baselines.}
We compare RayCode with three groups of baselines. The first consists of open-source video models with 7B--78B parameters that answer from sampled frames, including LLaVA-OneVision~\cite{llavaov}, LLaVA-Video~\cite{llavavideo}, Qwen2.5-VL~\cite{qwen25vl}, InternVL2.5~\cite{internvl25}, VideoLLaMA3~\cite{videollama3}, VideoChat-Flash~\cite{videochatflash}, and Qwen3-VL~\cite{qwen3vl}. The second consists of models specialized for spatial reasoning, namely SpatialLadder~\cite{spatialladder} and SpaceR~\cite{spacer} (reinforcement learning on spatial data), Spatial-MLLM~\cite{spatialmllm} (3D spatial encoder), VLM-3R~\cite{vlm3r} (reconstruction features), and VLM$^2$~\cite{vlm2} (3D memory). The third is the same Qwen3.5-9B checkpoint as RayCode, answering directly from 32 uniformly sampled frames on VSI-Bench and 30 on STI-Bench. This baseline isolates the effect of the ray representation and tools from the model weights.

%% file: sec/5_results.tex
\section{Results and Discussions}
\label{sec:results}

\begin{table*}[t]
\centering
\setlength{\tabcolsep}{2.5pt}
\renewcommand{\arraystretch}{1.0}
\newcommand{\rotsm}[1]{\rot{\fontsize{6}{7}\selectfont #1}}
\caption{\textbf{Evaluations on VSI-Bench and STI-Bench.}
RayCode ranks first on STI-Bench and second on VSI-Bench, behind only VLM$^2$-7B, which is trained on the same indoor scan collections as VSI-Bench.
Rank is by benchmark average (green: top three); bold marks the best result in each column.
Chance and human levels (tiny set) are from VSI-Bench~\cite{vsibench} and are not ranked.}
{\scriptsize
\begin{tabular}{r|cc|cc|cccccccc|cccccccc}
\multicolumn{5}{c}{} & \rotsm{Obj. Count} & \rotsm{Abs. Dist.} & \rotsm{Obj. Size} & \rotsm{Room Size} & \rotsm{Rel. Dist.} & \rotsm{Rel. Dir.} & \rotsm{Route Plan} & \rotsm{Appr. Order} & \rotsm{Dimension} & \rotsm{Spatial Rel.} & \rotsm{3D Grounding} & \rotsm{Displacement} & \rotsm{Speed \& Acc.} & \rotsm{Ego Orient.} & \rotsm{Trajectory} & \rotsm{Pose Est.} \\[1pt]
\hline
Methods & Rank & VSI-Bench & Rank & STI-Bench
 & \multicolumn{4}{c}{\cellcolor{numbg}VSI $\cdot$ Numerical} & \multicolumn{4}{c|}{\cellcolor{mcbg}VSI $\cdot$ Multiple-Choice}
 & \multicolumn{3}{c}{\cellcolor{stbg}STI $\cdot$ Static} & \multicolumn{5}{c}{\cellcolor{dybg}STI $\cdot$ Dynamic} \\
\hline
\rowcolor{secbg}\multicolumn{21}{l}{\textit{Baseline}} \\ 
Human Level & -- & 79.2 & -- & -- & 94.3 & 47.0 & 60.4 & 45.9 & 94.7 & 95.8 & 95.8 & 100.0 & -- & -- & -- & -- & -- & -- & -- & --  \\
Chance Level (Frequency) & -- & 34.0 & -- & -- & 62.1 & 32.0 & 29.9 & 33.1 & 25.1 & 47.9 & 28.4 & 25.2 & -- & -- & -- & -- & -- & -- & -- & -- \\ \hline
\rowcolor{secbg}\multicolumn{21}{l}{\textit{Open-source video models}} \\ 
LLaVA-OneVision-72B~\cite{llavaov} & 11 & 40.2 & 4 & 41.6 & 43.5 & 23.9 & 57.6 & 37.5 & 42.5 & 39.9 & 32.5 & 44.6 & 34.9 & 49.3 & 38.2 & 28.8 & \textbf{47.1} & 34.6 & 56.4 & 54.7 \\
LLaVA-Video-72B~\cite{llavavideo} & 10 & 40.9 & \rkC & 42.2 & 48.9 & 22.8 & 57.4 & 35.3 & 42.4 & 36.7 & 35.0 & 48.6 & 36.7 & 47.9 & 38.2 & 28.8 & \textbf{47.1} & 42.7 & \textbf{61.5} & 51.9 \\
Qwen2.5-VL-7B~\cite{qwen25vl} & 14 & 32.3 & 11 & 35.1 & 32.8 & 18.1 & 43.8 & 31.7 & 38.0 & 37.4 & 28.3 & 27.9 & 23.2 & 47.9 & 33.1 & 19.3 & 35.3 & 38.4 & 52.6 & 51.1 \\
Qwen2.5-VL-72B~\cite{qwen25vl} & 12 & 35.7 & 5 & 40.7 & 25.1 & 29.3 & 54.5 & 38.8 & 38.2 & 37.0 & 34.0 & 28.9 & 31.5 & 47.6 & 39.1 & 25.1 & 38.4 & 43.8 & 51.3 & \textbf{60.6} \\
InternVL2.5-78B~\cite{internvl25} & 8 & 44.4 & 7 & 38.5 & 52.0 & 31.2 & 55.2 & 49.5 & 55.2 & 41.4 & 30.4 & 40.3 & 29.9 & 52.8 & 31.6 & 24.9 & 37.2 & 49.2 & 43.6 & 53.6 \\
VideoLLaMA3-7B~\cite{videollama3} & 15 & 27.4 & 10 & 35.2 & 16.0 & 18.1 & 31.5 & 5.9 & 42.5 & 37.9 & 34.5 & 32.5 & 29.4 & 48.6 & 36.1 & 21.5 & 36.7 & 23.2 & 54.6 & 48.1 \\
VideoChat-Flash~\cite{videochatflash} & 13 & 32.4 & 9 & 36.3 & 38.1 & 15.8 & 44.1 & 26.6 & 43.7 & 43.2 & 27.8 & 19.9 & 33.6 & 51.4 & 33.1 & 27.1 & 32.3 & 22.2 & 54.2 & 51.4 \\
Qwen3-VL-8B~\cite{qwen3vl} & 5 & 52.7 & 6 & 39.4 & 52.1 & 44.7 & 60.4 & 43.1 & 56.6 & 56.3 & 38.1 & 70.2 & 27.0 & 48.6 & 37.2 & 23.7 & 38.1 & \textbf{59.5} & 39.7 & 54.2 \\ \hline
\rowcolor{secbg}\multicolumn{21}{l}{\textit{Open-source models trained for spatial or spatio-temporal reasoning}} \\ 
SpatialLadder-3B~\cite{spatialladder} & 7 & 44.8 & 12 & 27.1 & 62.1 & 35.3 & 61.9 & 41.4 & 45.6 & 46.4 & 27.3 & 38.5 & 31.8 & 21.2 & 18.6 & 24.6 & 24.2 & 45.9 & 35.9 & 26.7 \\
Spatial-MLLM-4B~\cite{spatialmllm} & 6 & 46.3 & 13 & 24.9 & 66.6 & 38.0 & 63.6 & 35.4 & 40.4 & 48.2 & 32.9 & 44.3 & 27.7 & 39.7 & 18.0 & 17.0 & 12.1 & 53.0 & 23.1 & 28.1 \\
SpaceR-7B~\cite{spacer} & 9 & 41.5 & 8 & 37.5 & 44.5 & 24.7 & 53.5 & 37.3 & 41.9 & 46.1 & 29.3 & 54.8 & 33.2 & 48.6 & 30.0 & 31.6 & 33.8 & 37.8 & 53.8 & 48.3 \\
VLM-3R-7B~\cite{vlm3r} & \rkC & 60.9 & -- & -- & 70.2 & 49.4 & 69.2 & 67.1 & 65.4 & 80.5 & 45.4 & 40.1 & -- & -- & -- & -- & -- & -- & -- & -- \\
VLM$^2$-7B~\cite{vlm2} & \rkA & \textbf{68.8} & -- & -- & \textbf{72.5} & \textbf{59.6} & 70.8 & \textbf{69.9} & \textbf{69.0} & \textbf{87.8} & \textbf{52.6} & 68.3 & -- & -- & -- & -- & -- & -- & -- & -- \\ \hline
\rowcolor{secbg}\multicolumn{21}{l}{\textit{Base model and ours (training-free)}} \\ 
Qwen3.5-9B, watching frames & 4 & 58.6 & \rkB & 42.8 & 60.5 & 41.7 & \textbf{72.3} & 54.6 & 68.9 & 52.7 & 47.6 & 70.6 & 28.4 & \textbf{56.2} & 37.5 & 28.8 & 38.1 & 42.7 & 56.4 & 54.4 \\
\thickhline
\rowcolor{oursbg}\textbf{RayCode (Ours)} & \rkB & 64.1 & \rkA & \textbf{52.8} & 68.9 & 46.3 & 68.8 & 62.0 & 61.7 & 81.8 & 50.8 & \textbf{72.4} & \textbf{46.7} & 51.4 & \textbf{60.3} & \textbf{45.0} & 45.6 & 56.2 & 60.3 & 56.7 \\ \thickhline
\end{tabular}%
}
\label{tab:main}
\vspace{-3 mm}
\end{table*}
\paragraph{Main Results.}
\label{sec:exp_main}

\Cref{tab:main} compares RayCode with general video models and models specialized for spatial reasoning. On VSI-Bench, RayCode achieves an average score of 64.1, outperforming its base model using 32 frames by 5.5 points and Qwen3-VL-8B by 11.4 points. Among the spatially trained baselines, only VLM$^2$ achieves a higher average score (68.8). The largest improvement over the base model is in relative-direction accuracy, which rises from 52.7 to 81.8, although the base model remains stronger on object size and relative distance. On STI-Bench, RayCode achieves an average score of 52.8, exceeding its base model by 10.0 points and LLaVA-Video-72B by 10.6 points. The gains are concentrated in three metric tasks derived from reconstructed geometry. RayCode scores 60.3 on 3D grounding, 45.0 on displacement, and 46.7 on dimensions, compared with the best baseline scores of 39.1, 31.6, and 36.7, respectively. On each of the remaining tasks, RayCode performs within five points of the strongest baseline. Together, these results show that RayCode achieves competitive spatial reasoning across diverse scenes without additional LLM training. The substantial gains in relative direction and metric estimation support the effectiveness of combining language reasoning with explicit geometric computation.



\paragraph{Impact of Perception.}
\label{sec:exp_r3d}
To further evaluate the potential gains from improved perception, we evaluate RayCode using ground-truth 3D boxes. On VSI-Bench, replacing predicted object geometry with ground-truth boxes~\cite{tsc}, while keeping camera poses, the record format, tools, and LLM fixed, improves the score by 23.0 points and reduces left--right reversals to 3.0\%, as shown in \cref{tab:ablation}. Approximately 80\% of previously incorrect answers become correct in this comparison, as discussed in Appendix (Sec. D, suggesting that perception is a major source of error. Room-size estimation remains unaddressed because object boxes do not provide the required room geometry. Route planning improves by only 3.2 points, with roughly one-third of its errors corrected, indicating that better object geometry alone is insufficient to resolve this task. On R3D-Bench, as shown in \cref{tab:r3d}, RayCode already performs comparably to the ground-truth setting on comparative questions, but substantial gaps remain in metric estimation (48.0--77.2 versus 88.5--100). Using ground-truth boxes raises the average score from 72.0 to 93.0. Together, these results identify perception as a major bottleneck and show that RayCode can benefit from more accurate geometry without changes to its reasoning pipeline.


\begin{table}[t]
\centering
\setlength{\tabcolsep}{3.5pt}
\renewcommand{\arraystretch}{0.9}   
\setlength{\aboverulesep}{0.2ex}    
\setlength{\belowrulesep}{0.3ex}    
\footnotesize                       
\caption{Perception versus ground-truth results on R3D-Bench. Ours: LLM reader using RayCode with predicted geometry. GT boxes: the same quantities computed from ground-truth 3D boxes.}
\begin{tabular}{lccc}
\toprule
R3D-Bench category & Ours & GT boxes & Gap \\
\midrule
Which is taller      & 87.0 & 84.3 & $-$2.7 \\
Whose top is higher  & 86.7 & 90.5 & 3.8 \\
Which is longer      & 94.4 & 88.5 & $-$5.9 \\
\midrule
How far              & 57.3 & 99.0 & 41.7 \\
How long             & 77.2 & 100.0 & 22.8 \\
How much taller      & 48.0 & 88.5 & 40.5 \\
How much longer      & 53.3 & 100.0 & 46.7 \\
\midrule
\rowcolor{gray!15}
Average              & 72.0 & 93.0 & 21.0 \\
\bottomrule
\end{tabular}
\vspace{-4 mm}
\label{tab:r3d}
\end{table}


\paragraph{Inference Efficiency.}
\label{sec:exp_cost}
On VSI-Bench, directly processing video frames requires 9{,}753 input tokens per question, almost all of them image tokens, as illustrated in \cref{tab:cost}. RayCode runs perception once per scene, taking 22.3\,s for the median held-out scene, or approximately 1.4\,s per question when amortized. Each question then requires only 3{,}914 text tokens, about 60\% fewer input tokens than the video-based baseline. Additionally, with thinking enabled, the LLM generates 361 tokens before answering and scores 64.1.
With thinking disabled, it answers in just 16 tokens and scores 61.0, still exceeding the video-based baseline by 2.4 points. These results demonstrate that RayCode reduces per-query token use by reusing scene perception and reasoning over compact ray records.


\begin{figure*}[t]
  \centering
  \includegraphics[width=1\textwidth]{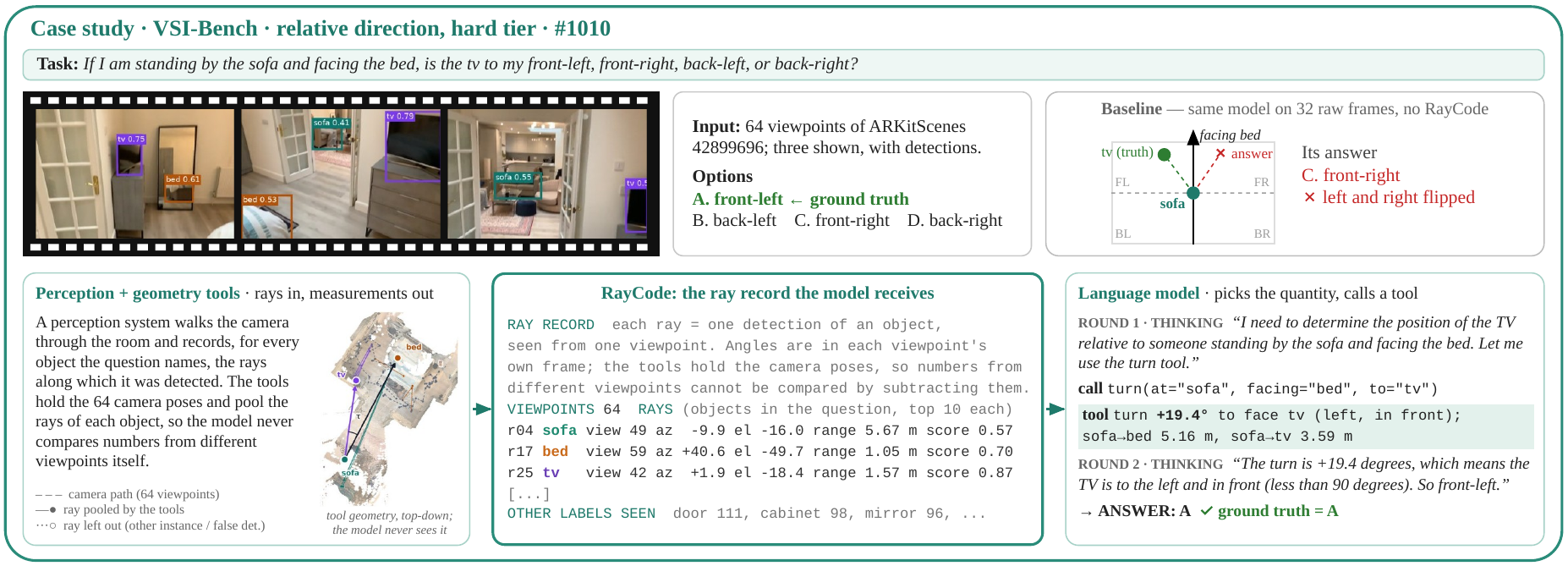}
\caption{\textbf{A hard-tier direction question from VSI-Bench.}
  Watching 32 frames, the same model answers front-right; reading RayCode, it calls \texttt{turn} once ($\tau=+19.4^\circ$: left and in front) and answers front-left.}
  \vspace{-3 mm}
  \label{fig:case}
\end{figure*}

\begin{table}[t]
\centering
\setlength{\tabcolsep}{4pt}
\renewcommand{\arraystretch}{0.9}
\setlength{\aboverulesep}{0.2ex}
\setlength{\belowrulesep}{0.3ex}
\footnotesize
\caption{Per-question inference cost on VSI-Bench. Token counts are medians over 80 questions; Avg.\ denotes the average score on the held-out set.}
\begin{tabular}{lrrr}
\toprule
Per question & Input tok. & Output tok. & Avg. \\
\midrule
Watching 32 frames             & 9{,}753 & 2   & 58.6 \\
Reading RayCode (thinking off) & 3{,}916 & 16  & 61.0 \\
\rowcolor{gray!15}
Reading RayCode (thinking on)  & 3{,}914 & 361 & 64.1 \\
\midrule
Perception, once per scene & \multicolumn{3}{r}{22.3\,s ($\approx$1.4\,s per question)} \\
\bottomrule
\end{tabular}
\vspace{-3 mm}
\label{tab:cost}
\end{table}


\paragraph{Ablation Study.}
\label{sec:exp_ablation}
\Cref{tab:ablation} reports ablations on the VSI-Bench evaluation split, varying one component of RayCode at a time. Specifically, processing 32 video frames instead of using RayCode lowers the average score by 5.5 points and the score on relative direction by 29.1 points, while increasing left--right reversals from 12.5\% to 41.3\%. Replacing calibrated readings with raw measurements reduces the average by 22.2 points but barely affects relative direction, which depends only on the turn. Giving the same reader with identical perceptual outputs as world-frame boxes and a coordinate calculator, as in spatial code~\cite{tsc}, lowers the average by 9.0 points and relative direction by 25.3 points, while raising reversals to 38.4\%. With perception fixed, these additional reversals point to errors in the interface's handling of reference frames. As expected, mirroring the reconstruction reverses the sign of all 376 turns requested by the reader while preserving their magnitudes, whereas rigid transformations leave the record and all tool outputs unchanged. These ablations clearly show that calibrated readings from the Ray World and explicit reference-frame handling are central to RayCode’s gains, while its tools remain invariant to rigid transformations and preserve the reconstruction’s handedness.

The final two rows replace predicted geometry with ground-truth boxes. Even with ground-truth geometry, world-frame code retains a 34.5\% left--right reversal rate and trails the ray representation by 33.0 points on relative direction, indicating persistent interface errors. By contrast, ground-truth boxes correct 69 of RayCode's 77 incorrect direction answers, identifying perception as the main source of its direction errors. RayCode therefore shifts the dominant bottleneck in directional reasoning from reference-frame handling to perceptual accuracy. This offers a more direct path to further gains, as increasingly capable perception models can improve geometric estimates without requiring changes to the reasoning interface.




\begin{table}[t]
\centering
\setlength{\tabcolsep}{4pt}
\renewcommand{\arraystretch}{0.9}
\setlength{\aboverulesep}{0.2ex}
\setlength{\belowrulesep}{0.3ex}
\footnotesize
\caption{\textbf{Ablations on VSI-Bench.} Reversed: left--right answers on the wrong side. $\Delta$ is against its own unchanged run (53.8).}
\begin{tabular}{lcccc}
\toprule
Variant & Avg. & $\Delta$ & Rel.Dir & Reversed \\
\midrule
RayCode (full)                        & \textbf{64.1} & --              & \textbf{81.8} & \textbf{12.5\%} \\
Input: 32 frames                      & 58.6 & $-5.5$          & 52.7 & 41.3\% \\
Rendering: raw measurements           & 41.9 & $-22.2$         & 80.9 & 19.4\% \\
Interface: world-frame code & 48.0 & $-16.1$          & 56.5 & 38.4\% \\
\midrule
Perception: GT 3D boxes    & 76.9 & $+12.8$         & 95.5 & 3.0\% \\
\quad + GT world-frame code   & 73.1 & $+9.0$         & 62.5 & 34.5\% \\
\bottomrule
\end{tabular}
\vspace{-5 mm}
\label{tab:ablation}
\end{table}

\vspace{-0.5 cm}
\paragraph{Case Study.}
\label{sec:exp_case}
\Cref{fig:case} traces a hard-tier direction question that requires identifying the correct quadrant, so both left--right and front--back judgments must be correct.
The same model given video frames answers front-right, reproducing the left--right reversal discussed in \cref{sec:intro}. 
RayCode provides the highest-confidence rays for the three objects, drawn from different viewpoints (49--50, 59--63, and 41--42).
Because these rays use different reference frames, their angles cannot be directly subtracted.
The model instead calls \texttt{turn(at="sofa", facing="bed", to="tv")}, which reports a $+19.4^\circ$ turn to the left with the TV in front, and answers front-left in two rounds. The remaining errors are largely perceptual. When a named object is observed from only one viewpoint and the detector boxes a different object, the tools correctly compute relations from the wrong rays, and the model inherits that error. 


%% file: sec/6_conclusion.tex
\vspace{-2 mm}
\section{Conclusion}
\label{sec:conclusion}

We identify world-frame representations as a major source of left--right errors in 3D reasoning because they require the language model to transform coordinates into the query’s reference frame while preserving handedness. RayCode instead represents detections as rays in their source viewpoints' coordinate frames and uses calibrated tools to compute spatial quantities in the query's reference frame. Perception runs once per scene, and no additional training is required. Across indoor, tabletop, and driving videos, RayCode improves the same model's accuracy over direct video input, with the largest gains on direction questions. 

Precise metric estimation, moving objects, and cross-view instance association remain constrained by perception. Our experiments show that more accurate geometry substantially improves answers without changes to the reasoning pipeline, offering a direct path to further gains through advances in perception models. We will release the tools and prompts to support further research connecting 3D perception with language-based spatial reasoning.




%% file: sec/7_suppl.tex
\clearpage
\setcounter{page}{1}
\maketitlesupplementary
\appendix

\providecolor{promptback}{RGB}{240,246,255}
\providecolor{promptframe}{RGB}{160,196,235}
\providecolor{prompttitle}{RGB}{25,70,130}

\renewcommand\thetable{A\arabic{table}}
\setcounter{table}{0}
\renewcommand\thefigure{A\arabic{figure}}
\setcounter{figure}{0}

\section{Experimental Setup}
\label{sec:supp_protocol}
This section lists the perception models that build the Ray World, describes the three benchmarks and their calibration and evaluation splits, and explains how we ran the baselines we evaluated ourselves.

\subsection{Perception Models}
\label{sec:supp_perception}
Each perception model can be replaced without changing the record, the tools, or the agent.

\noindent\textbf{Videos.} The detector is OWLv2 (base, patch 16, ensemble) with a score threshold of 0.15. It runs on the 64 keyframes that are reconstructed and on a denser set of 128 keyframes that only records when each object first appears. MapAnything reconstructs the 64 keyframes in a single pass and uses the camera intrinsics when the benchmark provides them.

\noindent\textbf{Questions about one frame.} On the static tasks of STI-Bench, a VLM (Qwen3.8) draws a box around each object the question describes in the question frame. It outputs boxes only and never sees the answer options. The metric point map of that frame gives the points of each object.

\noindent\textbf{Single images.} Depth Anything V2 provides metric depth.

\noindent\textbf{Egocentric sequences.} On R3D-Bench, the recorded depth and camera poses replace reconstruction, and the object masks tracked by the benchmark replace detection.

\subsection{Benchmarks}
\label{sec:supp_bench}
\textbf{VSI-Bench} asks about indoor walk-through videos, with eight tasks from object counting to route planning.
\textbf{STI-Bench} covers tabletop, indoor, and driving videos. Five of its eight tasks concern camera motion and three concern metric geometry in single frames.
Its length options are often only 7--11\% apart, which is finer than the precision of reconstructed lengths. A concurrent audit, cited in the main paper, shows that the rank of the correct option among the sorted choices leaks the answer. For comparability, we use the original release and do not tell the agent about this bias.
\textbf{R3D-Bench} asks quantitative questions about egocentric wearable sequences with depth and camera poses, and provides ground-truth 3D boxes. We evaluate its seven categories that involve no volume or pouring simulation.

\subsection{Splits and Metrics}
\label{sec:supp_splits}
Each benchmark is divided by scene, video, or sequence into a calibration split and an evaluation split before any evaluation question is read.
Every tool constant, every category prior, and every change to the prompt or the tools is fitted on the calibration split.
Every number we report for RayCode and for the base model comes from the evaluation split, which contains 96 scenes and 1{,}915 questions on VSI-Bench, 1{,}009 questions on STI-Bench, and 861 questions on R3D-Bench.
Baselines from the literature use the full benchmarks.
For the ten baselines we evaluated ourselves, \cref{tab:supp_split} compares the full benchmark with the evaluation split.
The evaluation split scores within 0.6 points of the full VSI-Bench and 0.9 points below the full STI-Bench on average, so this comparison, if anything, understates RayCode.
We use the official metrics, namely accuracy for multiple-choice questions and mean relative accuracy for numerical ones.
The VSI-Bench average is taken over eight tasks, with the three relative-direction levels averaged first, and an unparsable reply counts as wrong.

\begin{table}[t]
\centering\small
\begin{tabular}{llcc}
\toprule
Benchmark & Model & Full & Evaluation split \\
\midrule
VSI-Bench & InternVL2.5-78B & 44.4 & 44.2 \\
 & VideoChat-Flash & 32.4 & 32.0 \\
 & VideoLLaMA3-7B & 27.4 & 28.0 \\
\midrule
STI-Bench & LLaVA-Video-72B & 42.2 & 41.3 \\
 & LLaVA-OneVision-72B & 41.6 & 40.4 \\
 & Qwen3-VL-8B & 39.4 & 38.2 \\
 & SpaceR-7B & 37.5 & 36.9 \\
 & Qwen2.5-VL-7B & 35.1 & 33.5 \\
 & SpatialLadder-3B & 27.1 & 27.7 \\
 & Spatial-MLLM-4B & 24.9 & 23.6 \\
\bottomrule
\end{tabular}
\caption{\textbf{The evaluation splits are representative.} Baselines we evaluated, on the full benchmark and on the evaluation split on which RayCode is reported (VSI-Bench: 96 scenes, 1{,}915 questions. STI-Bench: 1{,}009 questions).}
\label{tab:supp_split}
\end{table}

\subsection{Baselines Evaluated by Us}
\label{sec:supp_baselines}
We evaluated the STI-Bench rows of LLaVA-OneVision-72B, LLaVA-Video-72B, Qwen2.5-VL-7B, Qwen3-VL-8B, SpatialLadder, Spatial-MLLM, and SpaceR, and the VSI-Bench rows of InternVL2.5-78B, VideoLLaMA3, and VideoChat-Flash.
All were run on the full benchmarks with the official protocols. On VSI-Bench we use the lmms-eval prompts with 32 frames. On STI-Bench we use the released script with at most 30 frames, and the average is taken over questions.
Models trained with a think/answer template are prompted with it. The 72B and 78B models run quantized (InternVL2.5-78B in AWQ, LLaVA-OneVision in FP8, LLaVA-Video in NF4).
Our reproductions of Qwen2.5-VL-7B (35.1) and SpaceR (37.5) on STI-Bench match the published averages (34.7 and 37.0).
The base model, Qwen3.5-9B watching frames, is evaluated on the same evaluation split as RayCode with 32 uniformly sampled frames on VSI-Bench and 30 on STI-Bench.
Other baselines are taken from the STI-Bench, Thinking with Spatial Code, and VLM$^2$ papers and from the methods' own papers, all cited in the main paper.

\section{Implementation Details}
\label{sec:supp_impl}
We give the construction of object rays, the association of rays into instances, the calibration of the tools, and the user prompt with the tool list.

\subsection{Object Rays}
\label{sec:supp_rays}
Each video is divided into equal-duration intervals, and the sharpest frame of each interval is kept as a keyframe.
For each detection, we take the confidently reconstructed points inside its box that lie near the dominant depth and keep a random sample of 384 of them.
Their median $\mathbf{z}$ in camera coordinates gives the range $d=\lVert\mathbf{z}\rVert$ and the direction $\mathbf{u}=\mathbf{z}/d$ of the object ray, as defined in Sec.~3.

\subsection{Association}
\label{sec:supp_association}
Rays of one label are visited from the largest detection to the smallest.
A ray joins the first instance whose running centre lies within $\max(1\,\text{m},\,0.6\,r)$ of its end point, where $r$ is the larger of the two object sizes. The size of an object is the 90th percentile of the distances from its points to their centre.
The running centre is the score-weighted mean of the end points already in the instance, and it is used only for this gate.
Once association is complete, the position $\mathbf{p}$ that the tools use is the geometric median of the instance, as stated in Sec.~3.
When a tool is called with a label and not a specific instance, it pools the instances whose best detection score is at least 0.85 of the best score of that label.

\subsection{Calibration}
\label{sec:supp_calibration}
Calibration follows the Ray Tools paragraph of Sec.~3.
For each positive-valued measurement channel, the raw measurement $m$ is divided by the multiplicative bias $b$, where $\log b$ is the median log ratio of the raw measurement to the ground truth on the calibration split.
The tool reports $m'=m/b$ with the interval $[m'e^{-\sigma},\,m'e^{\sigma}]$, where $\sigma$ is the robust standard deviation of the same log ratios, followed by the raw measurement.
The longest dimension of an object is further fused with the typical size of its category by inverse-variance weighting in log space.
Signed angles such as the turn are not rescaled.

\subsection{User Prompt and Tools}
\label{sec:supp_prompt_tools}
\begin{figure}[h]
  \centering
  \includegraphics[width=\linewidth]{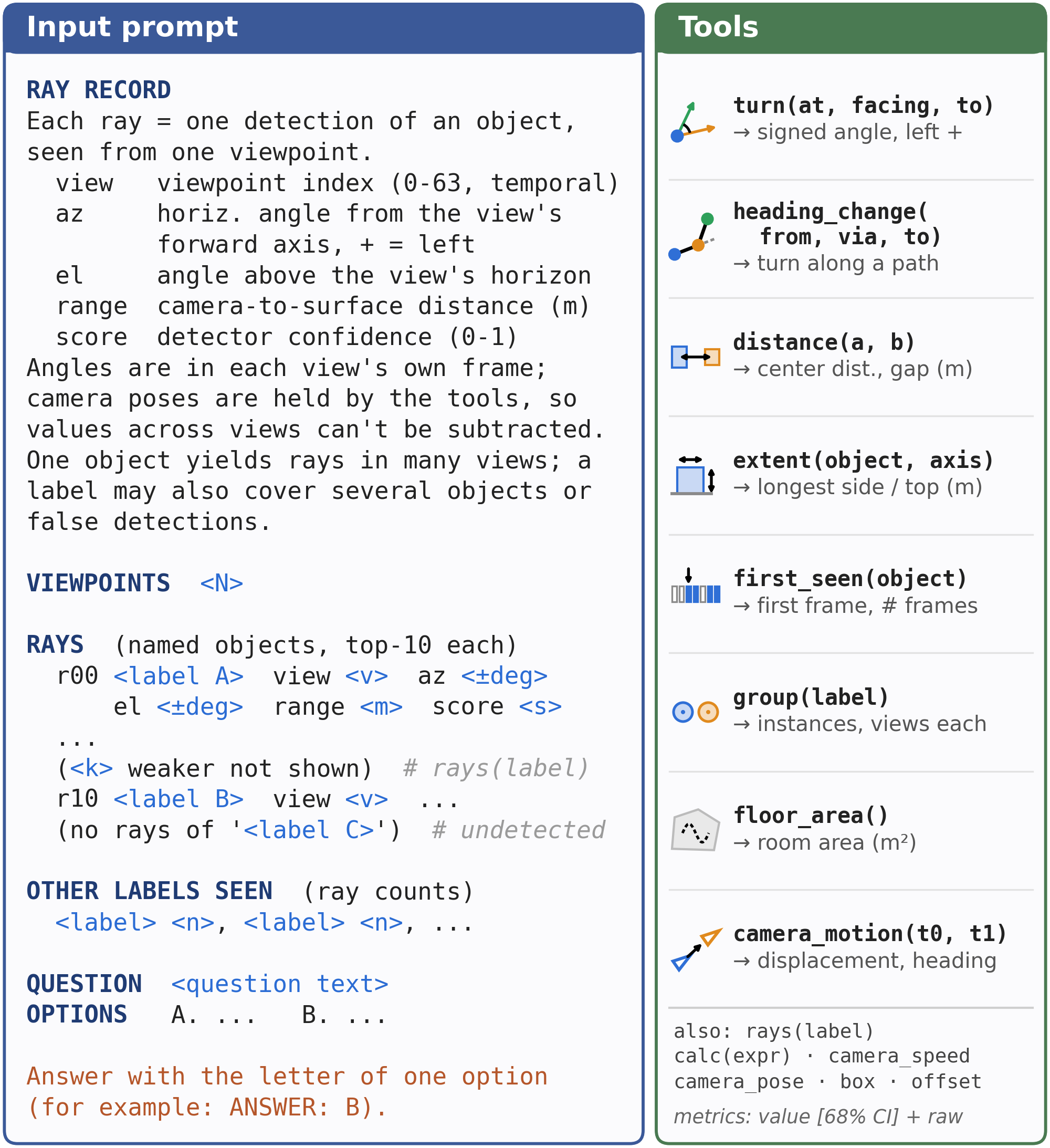}
  \caption{\textbf{User prompt and ray tools.} Left: the user prompt, with placeholders in blue. Right: the tools, each returning a measurement and never a verdict. \texttt{turn} gives the signed turn $\tau$ defined in Sec.~3, positive to the left. Metric outputs are a calibrated estimate with its 68\% interval, followed by the raw measurement.}
  \label{fig:tools}
\end{figure}

\Cref{fig:tools} shows the user prompt and the tools.
The prompt opens with a fixed header that defines the fields of a ray and states that angles from different viewpoints cannot be subtracted.
For each object named in the question, it then lists up to ten highest-confidence rays, each with an identifier the tools accept, and the number of weaker rays, which \texttt{rays} returns on request. If the object was not detected, the prompt says so.
Every other label appears only with its ray count.
The question, its options, and a fixed answer format close the prompt.
For walk-through videos the tools cover directions (\texttt{turn}, \texttt{heading\_change}), metric quantities (\texttt{distance}, \texttt{extent}, \texttt{floor\_area}), and instances and time (\texttt{group}, \texttt{first\_seen}), together with \texttt{rays} for listing further rays and \texttt{calc} for arithmetic.
Moving-camera videos add the camera tools (\texttt{camera\_motion}, \texttt{camera\_speed}, \texttt{camera\_pose}) and the tools for an object located in one frame (\texttt{box}, \texttt{offset}).
Each tool is declared to the model only by its name, argument schema, and a brief description, which carries its sign conventions.

\section{Prompt}
\label{sec:supp_prompts}
The agent uses one system prompt, shared across all benchmarks.
It states only the working procedure and does not prescribe tools for specific question types. Which tool computes which quantity, and with which sign convention, is stated in the tool descriptions passed through native function calling.
The user prompt is the ray record followed by the question and its options, as shown in \cref{fig:tools}.
The system prompt is reproduced verbatim below.
\label{sec:supp_prompt_general}

\begin{tcolorbox}[
  colback=promptback,
  colframe=promptframe,
  colbacktitle=promptframe,
  coltitle=prompttitle,
  fonttitle=\bfseries\small,
  title=\texttt{SYSTEM\_PROMPT},
  fontupper=\ttfamily\scriptsize,
  boxrule=0.6pt,
  arc=2pt,
  enhanced,
  breakable,
]
\begin{lstlisting}[basicstyle=\scriptsize\ttfamily, breaklines=true]
You are a spatial-reasoning agent. You cannot see the scene. A perception system
recorded, for each object the question names, the rays along which it was detected
(from which viewpoint, at what angle, how far away), and the camera's trajectory.
The tools hold the camera poses and 3D measurements and compute geometric quantities;
each tool's description states what it returns and its sign conventions.

How to work
1. Decide which measured quantity would settle the question.
2. Find the tool whose description computes it and call it; request all the
   measurements you need in the same turn.
3. Never derive directions, distances or sizes from the ray numbers yourself: each ray is in its own camera's frame.
4. Tool outputs are calibrated measurements, not answers. Apply the question's own definitions (e.g. what counts as behind) to them; when a tool gives a best estimate, use it rather than adjusting it.
5. If a named object was not detected, still answer with the most plausible option or a typical value.
6. Once the measurements settle the question, answer; do not repeat calls.

End your final reply with one line of exactly this form:
ANSWER: <option letter or number>
\end{lstlisting}
\end{tcolorbox}

\section{Failure Analysis}
\label{sec:supp_errors}
We trace the wrong answers back to perception or to the agent, and check that the boxes drawn for single-frame questions do not explain the gain on STI-Bench.

\subsection{Error Attribution}
Running the same agent on ground-truth 3D boxes (Impact of Perception, Sec.~5) separates perception from the agent.
About 80\% of RayCode's wrong VSI-Bench answers (score below 0.5) become right with ground-truth boxes, so their error lies in perception.
Among the answers that remain wrong, room size is the largest group at about 30\%, because the boxes do not provide room geometry. Absolute distance, route planning, and appearance order follow with 16--18\% each.
Relative direction accounts for only 8 of them, the direction errors left after ground-truth boxes correct 69 of 77 (Sec.~5).

\subsection{Locator Boxes and Fairness}
On the static tasks of STI-Bench, RayCode receives boxes drawn by a VLM in the question frame (\cref{sec:supp_perception}), while the base model watching frames must locate the objects itself.
To check that these boxes do not explain the gain, we give them as text to the base model watching the frames.
Its STI-Bench score on the evaluation split changes by $-0.8$ points. On dimensions, spatial relation, and 3D grounding, the three tasks the boxes are drawn for, it changes by $-5.2$, $0.0$, and $+1.3$ points.
The boxes alone therefore do not explain RayCode's gain.